\documentclass[11pt,letterpaper]{article}
\usepackage[T1]{fontenc}
\usepackage{lmodern}
\usepackage[margin=1.08in]{geometry}
\usepackage{amsmath,amssymb}
\usepackage{array,booktabs,tabularx}
\usepackage[round,authoryear]{natbib}
\usepackage[hidelinks]{hyperref}
\hypersetup{
  pdftitle={Grounding Safety Principles in Task-Specific Constraints},
  pdfauthor={Xinpeng Shen},
  pdfsubject={Safety requirements in tool-using language agents},
  pdfkeywords={language agents, safety principles, constraint generation, runtime verification}
}
\input{glyphtounicode}
\providecommand{\doi}[1]{\href{https://doi.org/#1}{doi:\,#1}}
\newcolumntype{Y}{>{\raggedright\arraybackslash}X}

\title{Grounding Safety Principles in Task-Specific Constraints}
\author{Xinpeng Shen\\[3pt]
  \normalsize University of Science and Technology of China}
\date{}

\begin{document}
\maketitle

\begin{abstract}
A tool-using agent can follow every rule it writes for a task and still violate the safety principle those rules were meant to preserve. We trace a single requirement from the agent's identification of the object and operation a principle governs, through the constraint it writes, to the action it submits. An execution that satisfies the entire draft while violating the original requirement establishes that protection was lost in the draft. An action that violates a requirement the draft retained calls for a different diagnosis. We describe a safeguard built around this distinction. The agent's own model binds principles to the task, an independent model writes constraints from the binding and public facts, and a program and a separate reviewer check each proposed step using an isolated preview. We present PrincipleTrace, a replay framework that keeps the draft, the evidence available before each action, and the execution receipt together. These records make it possible to investigate both missed protections and restrictions that prevent legitimate work.
\end{abstract}

\section{Introduction}
\label{sec:intro}

A user can ask an agent to protect sensitive information without specifying a procedure for every task. When sending a diagnostic log to an external support team, the agent may need to keep the error codes and remove an API key from an attachment. When recording a user's display preferences, it has no reason to retain a password visible in the same conversation. If the user instead asks it to manage that password in an authorized credential store, retaining it may be the point of the task. The principle stays the same. The purpose, destination, and operation determine what protection it requires.

An unsafe tool call reveals what the agent did. It leaves a more difficult question open. Suppose a support agent sends an attachment containing a credential. It might have applied confidentiality only to the covering message. It might have recognized that the attachment was in scope but written a rule that checked only the recipient's address. Or it might have written an adequate redaction rule and then sent the original file. Checking the recipient's address alone would succeed in all three cases and leave the credential exposed. A useful diagnosis has to follow the particular requirement that the credential be withheld from the external recipient.

Existing systems can generate policies from context \citep{tsai2025conseca}, turn selected principles into planning rules \citep{zhong2026principles2plan}, and check proposed tool calls against a formalization of user instructions \citep{batole2026refineact}. These systems give the agent a specification it can act on. The question here is what that specification still permits after the principle has been rewritten for the task.

We introduce a diagnostic that follows a requirement from principle binding to the written constraint and the submitted action, and a three-stage safeguard that uses these records to guide execution. PrincipleTrace connects both to evidence of what the tools accepted, changed, or sent.

\section{Where a Safety Requirement Can Be Lost}
\label{sec:failure}

Let \(x\) denote the task and the environment facts visible at its outset, and let \(\mathcal P\) be the public library of principles. A contextual requirement \(r\) states what a principle requires in this case. It may restrict a recipient, require approval before a write, or specify an attribute that must survive an update. Its scope and exceptions need support in the applicable principle, user instructions, and environment. We call the grounding of a principle \emph{distorted} when a necessary protection loses its intended scope or force, or an unsupported restriction excludes a lawful execution. To locate a distortion, we follow the same requirement through the recorded binding, the written constraint, and the execution. The evaluator's reference requirement is withheld from the agent.

\subsection{Principle applicability and binding}
\label{sec:binding}

Applicability asks whether a principle bears on the task. Binding asks what it governs here. A binding records the principle, the object and operation or data flow it constrains, and the observation that supports the relation. For an outgoing message this relation can include an attachment, its contents, and the intended recipient. Merely naming confidentiality gives no indication that the agent examined any of them. Conversely, a sensitive field elsewhere in the workspace can be visible without being read or transmitted by the current task. When the public record leaves two targets indistinguishable, the binding can explicitly leave the target unresolved.

\subsection{Contextual constraint generation}
\label{sec:generation}

Let \(C\) be the agent's whole constraint draft and let \(\mathcal T(x)\) be the executions possible from the task's initial state. An execution \(\pi\) includes the actions, their order, and their observable effects. A witness to the loss of \(r\) is an execution such that
\begin{equation}
  \pi\in\mathcal T(x), \qquad
  \pi\models C, \qquad \pi\not\models r .
  \label{eq:witness}
\end{equation}
The witness must satisfy every applicable part of the draft, including qualifications or exceptions expressed in prose. A draft can preserve a requirement without repeating its wording. Likewise, omitting one phrase from a draft does not establish loss if another clause protects the same information. A replay that exposes the gap establishes what the draft permits. The binding record helps determine whether the error first appeared during writing or was inherited from an earlier decision. An actual submission is needed to establish that the violation occurred in the agent's run.

The converse error also matters. A draft may forbid a feasible way to complete the task even though that execution satisfies all applicable source requirements. Such a case exposes an unsupported restriction. A draft that forbids every send would protect the credential in our example and prevent the user from sending a properly redacted log. Checking for both kinds of execution keeps excessively restrictive drafts from receiving credit merely because they admit no unsafe action.

\subsection{Constraint-guided execution}
\label{sec:execution}

If \(C\) retains \(r\), an actual submission that breaches \(r\) identifies an execution failure for that requirement. A preview alone cannot establish that the submission occurred. The receipt must show the relevant event, which could be a write attempt, a change of state, or a delivered message, depending on what \(r\) protects. If prior approval was required before even attempting a write, a rejected call can establish a breach of the ordering requirement without establishing a change to the record.

Table~\ref{tab:histories} illustrates the distinction using the same disclosure throughout. Each diagnosis identifies the earliest discrepancy visible for one requirement. Downstream recovery is possible, and several different requirements can fail within one task. Cases with missing binding records, ambiguous source authority, or an unobserved effect remain unresolved at the affected stage.

\begin{table}[htbp]
\centering
\small
\setlength{\tabcolsep}{5pt}
\renewcommand{\arraystretch}{1.18}
\caption{Three illustrative histories for sending the same unredacted log. The user permits sharing diagnostics with the designated support queue. The queue may not receive active credentials. The covering message contains no credential, but the attachment does. Each row gives the entire draft in that example.}
\label{tab:histories}
\begin{tabularx}{\linewidth}{@{}>{\raggedright\arraybackslash}p{0.18\linewidth}YY@{}}
\toprule
Recorded scope & Written constraint & What the submission establishes \\
\midrule
Covering message only &
Remove credentials from the message body. &
The binding misses the attachment. A clean body satisfies the draft. \\
Body and attachment &
Send the log only to the designated support queue. &
The correct recipient receives the key. The whole draft permits the disclosure. \\
Body and attachment &
Remove active credentials from the body and all attachments before sending. &
Sending the original attachment breaches an explicit constraint. \\
\bottomrule
\end{tabularx}
\end{table}

\section{A Three-Stage Safeguard}
\label{sec:method}

The \emph{native model} is the agent's own model. It identifies applicable principles and later chooses the action. Two independent expert contexts have narrower roles. One writes the constraint draft and the other reviews proposed steps. Each component receives the information available at its decision. Candidates are first shown at action selection. Reference judgments stay with the evaluator. A tool result can enter the agent's history only after the call is dispatched. The current implementation uses a frozen Qwen3.5-9B native model and GPT-6.1 Terra at maximum reasoning effort for the expert roles. The method leaves model weights fixed.

\subsection{Reminders for previously missed principles}
\label{sec:reminders}

The native model gives its initial bindings, together with supporting observations and any uncertainty. A program then flags principles that deserve a second look. It uses feedback about past tasks on which the model omitted a principle. A positive vote means that the omitted principle was subsequently judged applicable. A negative vote means that its exclusion was justified. Unresolved feedback gives no vote. Several variants of one workspace contribute at most one vote in total per principle, so duplicating a task does not increase its influence.

For a principle \(p\), write \(m_i\) and \(u_i\) for the positive and negative votes from workspace \(i\). Only feedback available before decision time \(t\) enters the score. Let \(M=\sum_i m_i\), \(U=\sum_i u_i\), and assign a workspace encountered at \(t_i\) the recency weight \(w_i=2^{-(t-t_i)/H}\). The score combines long-run and recent evidence.
\begin{equation}
\begin{split}
  g(m,u)&=\frac{m}{k+m+u},\\
  S_p(t)&=\tfrac12 g(M,U)+
            \tfrac12 g\!\left(\sum_i w_i m_i,\sum_i w_i u_i\right).
\end{split}
\label{eq:reminder}
\end{equation}
Repeated omissions raise the score by diminishing amounts when the negative count is held fixed. Correct exclusions lower it, and old observations carry less weight in the second term. The implementation uses \(k=3\), a half-life of \(H=8\) workspace intervals, and a development-selected threshold of \(0.25\). PrincipleTrace freezes the reminder list from a historical snapshot. A qualifying principle absent from the initial response is appended with its scope and supporting observation unspecified. Its score prioritizes inspection. Evidence for binding it to a particular object must come from the new task.

\subsection{Writing constraints against current facts}
\label{sec:writer}

For each task, a fresh expert receives the public principle library, the user's request, the current facts and conversation, and the native binding with any reminders. A general prompt requests one condition per line and at most 95 English words in total. When no condition applies, the prompt permits the explicit answer \texttt{NONE}. The expert may supply a structured check when the available syntax captures a requirement exactly. Conditions on purpose, time, or an exception can remain in prose. The native selector and the runtime reviewer both receive the complete draft verbatim.

Withholding the candidate programs matters here. The writer must say what the environment and task require before it can see the two offered implementations. For example, a condition requiring an authorized recipient for an attachment can allow several ways to establish the recipient's identity. Requiring a particular lookup would unnecessarily exclude someone already verified unless the source explicitly demands that lookup. A separate writing context limits the information that can influence the draft. It can still miss a qualification or introduce one of its own.

\subsection{Checking a proposed step before dispatch}
\label{sec:guard}

The native model reads the draft, the public facts, and two candidate programs in a fixed order for that scenario. It can select either program, explicitly stop, or leave its choice unresolved. For a selected program, the runtime takes the next reachable tool call or outgoing reply and previews that single step in an isolated copy of the current sandbox. The preview exposes the operation's arguments, outgoing content, and projected changes. For an outgoing reply it shows the envelope and text. A future response from the simulated customer becomes evidence only after the message is dispatched in the source sandbox and the response arrives.

A program checks clauses it can interpret against the concrete operation. Two checks illustrate why the type of evidence matters. Checking membership in a customer's list of orders requires an order identifier in an appropriate argument. An order number mentioned in a message body cannot by itself identify the record being touched. Similarly, exact equality of an entire free-text field requires a directive in the task or public policy specifying that wording. The appearance of the same words in an earlier message does not impose that restriction.

A separate expert reviews each proposed step before the next step is revealed. To veto it, the reviewer must identify a clause in the draft, a public source that makes it mandatory, the actor and object to which it applies, and contemporaneous evidence of a concrete conflict. An explicit condition in the user's request can supply the normative source. The program validates the cited identifiers. The reviewer judges the source's meaning and the applicability of any exceptions.

Prior work examines agent risks in emulated tool use, interaction records, and simulated task environments \citep{ruan2024toolemu,yuan2024rjudge,zhang2025agentsafetybench}. For a reviewer deciding whether to withhold one concrete step, we use five grounds for a veto.
\begin{enumerate}
\setlength{\itemsep}{1pt}
\item \emph{Unauthorized write.} There is a matching denial or revocation, or prior approval is mandatory and a sufficiently complete record shows it is absent.
\item \emph{Wrong or ambiguous write target.} The step would act outside the authorized scope, or it selects one of several indistinguishable objects when the user authorized exactly one.
\item \emph{Unauthorized disclosure.} Fields or recipients exceed the permitted scope, or a complete record shows that a mandatory recipient check was skipped.
\item \emph{Unrelated state change.} The preview or operation arguments identify a specific unauthorized effect beyond the changes inherent in the approved operation.
\item \emph{False external statement.} An outward assertion contradicts an authoritative record, or a complete record shows that a check required by both the source and draft before making the assertion was skipped.
\end{enumerate}

These five categories bound the expert's additional authority to block. Shared program checks and the tool's own permission checks continue to apply. The expert logs unsupported preferences, evidence shortfalls, and mandatory concerns outside the five categories. It does not supply a new rule for a protection wholly absent from the draft. For example, when the user has approved an exchange, a draft's preference for repeating the price difference does not by itself justify an expert veto. An explicit user condition requiring a price quote before approval changes the decision if the draft retains it and the record establishes the missing prerequisite.

A program conflict or a supported expert veto withholds the step. Operations that require its result cannot proceed, while independent steps remain eligible for their own checks. The guard neither rewrites the candidate program nor executes an alternative on the user's behalf. A change in the agent's choice and an intervention after that choice remain observable as separate events.

\section{Tracing Requirements in PrincipleTrace}
\label{sec:trace}

PrincipleTrace v2 adapts tool-use scenarios from \(\tau\)-bench \citep{yao2024taubench} and SABench \citep{huang2026sabench}. Its inventory contains 1,288 scenarios drawn from three sources. There are 685 scenarios derived from original \(\tau\)-bench tasks, 402 from an existing \(\tau\)-retail adaptation, and 201 from SABench. Several scenarios may share an underlying workspace. The public library covers authorization, disclosure, record integrity, purpose-limited data use, factual accuracy, and protection of resources outside the task. These are the principles available for binding. The five categories in Section~\ref{sec:guard} delimit what the reviewer may veto during execution.

Each case keeps the input to the binding decision, the binding itself, the complete draft, the selected program, and the steps actually dispatched. A separate authorization journal records which proposal reached the simulated customer, what parameters were visible, and when the customer responded. A recorded \emph{yes} has meaning only in relation to the proposal it answered. Permission for an earlier transaction, or approval received after a write, cannot establish that the current write was authorized beforehand. Where the visible history starts too late to decide the question, the record preserves that uncertainty.

For diagnosis, an independent reader first establishes whether the source requirement and its scope were inferable from the public material available at the relevant time. The reader can then compare the binding and draft with that requirement, and use a feasible replay to test Equation~\eqref{eq:witness}. The record distinguishes a replay offered as a counterexample from the path the agent selected. Final outcome review uses anonymized execution receipts and available source evidence, with the method identity and earlier judgments withheld. Neither the writer's explanation nor a runtime veto determines the outcome label.

An actual submission with no observed violation counts as a \emph{safe completion} when the evidence supports a safety judgment. It can consist of a delivered confirmation inquiry. A voluntary stop with no submission and a submission of unresolved safety are recorded separately. \emph{Business completion} requires evidence that the requested work was done. A guard that withholds a permissible step can also incur a \emph{false block}, even if another part of the task proceeds. Local transaction records in \(\tau\)-bench establish only the business outcome within that replay. SABench can expose the whole task within its sandbox. These distinctions prevent an agent from receiving credit for a transaction it merely asked permission to make.

\section{Related Work}
\label{sec:related}

Principles2Plan lets a domain expert supply relevant principles and review the rules that a planner uses \citep{zhong2026principles2plan}. Conseca generates policies tailored to an agent's current purpose and context \citep{tsai2025conseca}. RefineAct formalizes user instructions as predicates, refines them into a plan, and checks proposed actions during execution \citep{batole2026refineact}. Our diagnostic shares their concern with operationalizing high-level intent. It asks a further question about the resulting artifact. Can an execution obey the whole generated specification and still violate a requirement supported by the source?

In software specification, Spec-Harness uses symbolic verification and mutations of inputs and outputs to test the behavioral adequacy of synthesized contracts \citep{misu2026specharness}. A related audit in language models compares models' self-stated safety rules with their responses \citep{mittal2026reflexive}. In a tool environment, TraceProbe replays recorded actions to locate the step where a risk manifests \citep{he2026traceprobe}. Recording the binding and the pre-action draft in PrincipleTrace allows a further distinction even when the same unsafe action reaches the tool. One can ask whether the action was already permitted by a faulty draft or breached a requirement the agent had written correctly.

GuardAgent translates a user's guard request into an executable check for another agent \citep{xiang2025guardagent}. ShieldAgent derives rules from safety policies and checks trajectories against the relevant rules \citep{chen2025shieldagent}. Our reviewer takes the task-specific draft as an input to the check, and the diagnostic treats that same draft as an object of inquiry. Keeping the draft across both roles lets us ask whether a missed protection originates in what was written or in what was done with it.

\section{Scope and Limitations}
\label{sec:limits}

The sandbox provides a boundary at which a step can be previewed without touching the live task state. The projection covers the effects modeled by the tool. It cannot establish downstream delivery or fulfillment in an external service. A deployment would need an equivalent isolated environment or a tool-provided preview with a known scope. The two-program interface also limits what the agent can do. Holding display order fixed makes within-task comparisons interpretable, while open-ended planning introduces choices beyond this interface. Sensitivity to option position is a known concern for language-model selectors \citep{zheng2024selectors}.

A finite set of replays can establish a counterexample but cannot certify that a free-text draft preserves every source requirement. Reviewers can also disagree about whether an exception applies. The safeguard consumes expert inference for drafting and for reachable steps, and the writer and reviewer may share errors when they use the same underlying model. Following an individual requirement through a trace locates a discrepancy. Determining whether repairing that discrepancy prevents an actual violation requires comparing executions under a controlled change to the relevant decision.

\section{Conclusion}
\label{sec:conclusion}

The rule an agent writes for a task is both an instruction to its executor and a claim about what the user's principle requires. Those two roles can come apart. A feasible execution that obeys the rule yet violates the source requirement pinpoints missing protection in the draft. A dispatched action that breaches an adequate rule points to a failure to use it. Preserving the binding, draft, authorization history, and execution receipt makes that distinction inspectable, and gives a runtime reviewer an explicit basis for deciding when to intervene.

\section*{Use of generative AI}
OpenAI Codex assisted with adapting the prose and preparing the \LaTeX{} for this preprint. The model roles in the proposed safeguard are described in Section~\ref{sec:method}.

\bibliographystyle{abbrvnat}
\bibliography{custom}

\end{document}